\documentclass[runningheads]{llncs}

\usepackage[T1]{fontenc}
\usepackage{amsmath,amssymb,mathtools}
\usepackage{booktabs}
\usepackage{graphicx}
\usepackage{xcolor}
\usepackage{hyperref}

\newcommand{\R}{\mathbb{R}}
\newcommand{\E}{\mathbb{E}}
\newcommand{\cvec}{\mathbf{c}}
\newcommand{\xvec}{\mathbf{x}}
\newcommand{\hvec}{\mathbf{h}}
\newcommand{\Psimat}{\boldsymbol{\Psi}}

\newcommand{\cobs}{\cvec_{\mathrm{obs}}}
\newcommand{\Tobs}{T_{\mathrm{obs}}}
\newcommand{\Tpred}{T_{\mathrm{pred}}}

\begin{document}

\title{Legendre Flow Matching: Compact Generative Modeling of Irregular Time Series}
\titlerunning{Legendre Flow Matching}
\author{Michail Spitieris\inst{1} \and Massimiliano Ruocco\inst{1,2}}
\authorrunning{M. Spitieris and M. Ruocco}
\institute{SINTEF Digital, Trondheim, Norway\\
\email{michail.spitieris@sintef.no}
\and
Norwegian University of Science and Technology (NTNU), Trondheim, Norway\\
\email{massimiliano.ruocco@ntnu.no}}
\maketitle

\begin{abstract}
Diffusion- and flow-based generative models for time series operate on the
raw sequence, requiring expensive sequence architectures and a fully
observed, regular grid. We propose \emph{Legendre Flow Matching (LFM)},
which models the distribution of time-series windows in the coefficient
space of a truncated Legendre expansion. The projection is a fixed
least-squares map --- no autoencoder --- so the only trained component is a
small MLP velocity field on the coefficients; the coordinates are
interpretable, and the continuous-time basis lets partially observed
contexts enter through the projection alone, with a light training
augmentation making forecasts robust to $30$--$50\%$ missing context. One
recipe serves both forecasting and generation, scoped by the truncation
error to relatively smooth series. Across a standard forecasting benchmark
spanning the smooth regime to the scoping boundary, LFM delivers
competitive-to-best probabilistic accuracy and generates samples whose
downstream predictive value matches that of real data; under substantial
missing context it overtakes the strongest baselines even where it trails
them when fully observed.

\end{abstract}

\section{Introduction}

Denoising diffusion and flow matching are \emph{multi-purpose} generative
models for time series: one model of the data distribution can be reused
for generation, probabilistic forecasting, imputation, and anomaly
detection \cite{kollovieh2023tsdiff,tashiro2021csdi}.
TSDiff \cite{kollovieh2023tsdiff} trains a single unconditional diffusion
model and uses it to forecast, to refine other forecasters, and to
synthesize training data. We revisit the \emph{representation} such models
operate on, rather than the generative principle itself.

These models act directly on the raw sequence, so at every sampling step
the network must capture temporal dependence across hundreds of steps using
dilated convolutions, recurrence, attention, or state-space layers.
They also presuppose a fixed, fully observed grid: irregularly observed
history must first be imputed, entangling the forecast with the
imputation. A natural
alternative is to model the distribution in a reduced representation;
prior work uses Fourier-domain diffusion, trend--seasonality
decompositions \cite{yuan2024diffusionts}, or learned latents, but
localized bases need scale selection and Fourier bases assume
(quasi-)periodicity and uniform sampling.

We instead use a \emph{global} polynomial basis: each window is projected
onto the first $N{+}1$ shifted Legendre polynomials and the distribution
of the coefficient vectors is learned with flow matching
\cite{lipman2023flow,tong2024improving}. This has four consequences.
\emph{(i)} The basis is continuous in time, so projection and
reconstruction only evaluate polynomials at the observed timestamps:
irregular or missing samples change the projection, not the model, and
forecasting needs no imputation. \emph{(ii)} The representation is compact
($N{+}1{=}51 \ll L{=}360$), so the velocity field is a small MLP rather
than a sequence model and ODE sampling is cheap. \emph{(iii)} The basis is
fixed and data-independent: no scales, knots, or frequencies are
chosen. \emph{(iv)} The coordinates are interpretable ($c_0$ the mean,
$c_1$ trend, $c_2$ curvature, $\ldots$), so generation can be steered by
editing coefficients. Orthogonal-polynomial projections of signal history
also underpin the Legendre Memory Unit \cite{voelker2019lmu} and HiPPO
\cite{gu2020hippo}, which we repurpose as a generative state space. The
price is approximation error on rough signals, so we scope the method to
datasets admitting a smooth representation, quantified by the truncation
error (Sect.~\ref{sec:setup}). Our contributions are LFM; its
sampling-pattern-agnostic, thinning-robust conditioning; the smoothness
criterion; and a preliminary benchmark evaluation.

\section{Related Work}

\textbf{Diffusion and flow matching for time series.}
CSDI \cite{tashiro2021csdi} uses conditional score-based diffusion for
imputation and forecasting; TSDiff \cite{kollovieh2023tsdiff} trains
unconditionally and forecasts by self-guidance; TSFlow
\cite{kollovieh2025tsflow} brings flow matching with Gaussian-process
priors. All act on the raw sequence over a fixed grid, handling
missingness (where supported) by mask-conditioned training or mask-aware
guidance; LFM acts on a spectral compression agnostic to the sampling
pattern.

\textbf{Reduced representations.}
Diffusion-TS \cite{yuan2024diffusionts} and Fourier/wavelet-domain
diffusion \cite{wang2025waveletdiff} also shrink the modeling space, and
latent diffusion learns an autoencoder; ours is a fixed orthogonal
projection with known truncation error, repurposing the LMU/HiPPO
projection \cite{voelker2019lmu,gu2020hippo} from online memory to
generative state space.

\section{Method}

\begin{figure}[t]
\centering
\includegraphics[width=0.82\textwidth]{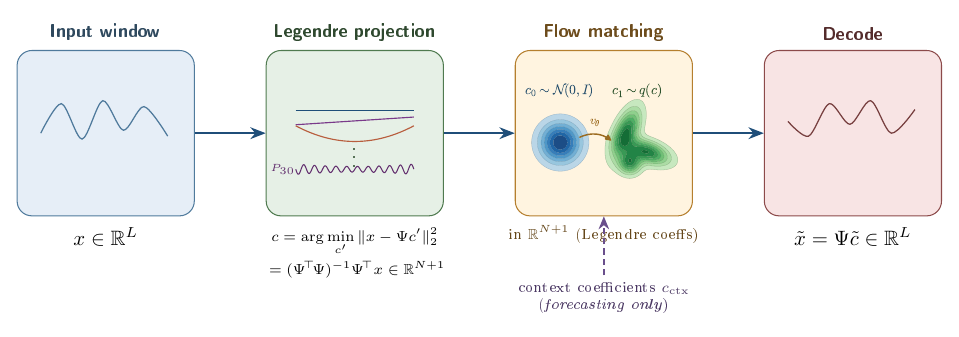}
\caption{Legendre Flow Matching. A window $x$ is projected onto a fixed
Legendre basis to coefficients $c\in\R^{N+1}$; a small flow-matching MLP
$v_\theta$ --- the only learned component --- transports a Gaussian prior
to the coefficient distribution $q(c)$; the fixed decoder maps a generated
coefficient $\tilde c\sim q(c)$ to a signal $\tilde x=\Psi\tilde c$ (a new
window, not a copy of the input). The same recipe yields unconditional
generation and, conditioned on the context's own coefficients
$c_{\mathrm{ctx}}$, forecasting (trained separately). Coefficients have
fixed meanings (level, trend, $\dots$), and the continuous-time basis lets
irregular or missing observations change only the rows of $\Psi$.}
\label{fig:arch}
\end{figure}

\textbf{Legendre coefficient representation.}
Let $\xvec=(x(t_1),\dots,x(t_L))$ be a window with timestamps rescaled to
$t_i\in[0,1]$, standardized by its scale (the mean absolute value of the
observed context). With $\{P_n\}_{n=0}^{N}$ the shifted Legendre
polynomials, orthogonal on $[0,1]$, and $\Psimat\in\R^{L\times(N+1)}$,
$\Psimat_{in}=P_n(t_i)$, the representation is the least-squares projection
\begin{equation}
\cvec(\xvec)=\operatorname*{arg\,min}_{\cvec\in\R^{N+1}}
\lVert\xvec-\Psimat\cvec\rVert_2^2
=(\Psimat^\top\Psimat)^{-1}\Psimat^\top\xvec,
\qquad \tilde\xvec=\Psimat\cvec,
\label{eq:proj}
\end{equation}
computed once per window; reconstruction is a single matrix product.
Because \eqref{eq:proj} only evaluates $P_n$ at the observed timestamps,
missing values and irregular grids change only the rows of $\Psimat$, not
the representation; and, as noted, the coordinates are interpretable, so
generation is controllable by clamping or conditioning a subset of them.
The projection is a low-pass operation: for windows with Sobolev
regularity the truncation error decays algebraically in $N$ (and
super-algebraically for analytic signals) \cite{wang2012legendre}, but
slowly for spiky or discontinuous signals --- the reconstruction floor we
scope around in Sect.~\ref{sec:setup}.

\textbf{Flow matching in coefficient space.}
We learn $\cvec_1\sim q(\cvec)$ with conditional flow matching
\cite{lipman2023flow}. With prior $\cvec_0\sim\mathcal N(\mathbf 0,\mathbf
I_{N+1})$, path $\cvec_\tau=(1-\tau)\cvec_0+\tau\cvec_1$, and velocity
$v_\theta$,
\begin{equation}
\mathcal L(\theta)=\E_{\tau,(\cvec_0,\cvec_1)}
\big\lVert v_\theta(\cvec_\tau,\tau,\hvec)-(\cvec_1-\cvec_0)\big\rVert_2^2 ,
\label{eq:cfm}
\end{equation}
where $\hvec$ is an optional conditioning vector. Pairs
$(\cvec_0,\cvec_1)$ are coupled per mini-batch by exact optimal transport
on the squared Euclidean cost \cite{tong2024improving}, which straightens
the paths. Since the state is a coefficient vector, $v_\theta$ is a small
MLP fed $(\cvec_\tau,\tau)$ directly; sampling integrates the ODE with
$32$ Euler steps.

\textbf{Two modes.}
\emph{Generation} uses $v_\theta(\cvec_\tau,\tau)$ with no conditioning:
sample $\cvec_0$, integrate, decode $\tilde\xvec=\Psimat\cvec_1$.
\emph{Forecasting} splits the window into a context ($\Tobs$ steps,
possibly partial) and a horizon ($\Tpred$); the context is summarized by
its own Legendre coefficients $\cobs$ (degree $N_{\mathrm{obs}}$), and a
zero-initialized FiLM generator maps $\cobs$ to per-layer scales and shifts
that modulate $v_\theta$. Two details make this robust under partial
observation. The context projection is ridge-regularized
($\lambda$ at $10^{-2}$ of the mean Gram diagonal, train and test alike),
since least-squares fits on thinned grids can be ill-conditioned; and
training augments the conditioning: with probability $1/2$ a batch's
context coefficients are recomputed from a random subset of points
($p\sim\mathcal U(0.1,0.5)$ removed, never beyond the evaluation maximum),
exposing the conditioner to partial-observation statistics, while the
other half keep the full context so fully observed accuracy is preserved.
At test time we draw $K{=}100$ samples, decode, and read out the horizon,
with scale computed from observed context values only.

\section{Experimental Setup}\label{sec:setup}

\textbf{Datasets.}
We follow the TSDiff benchmark protocol \cite{kollovieh2023tsdiff}
(univariate GluonTS \cite{alexandrov2020gluonts} datasets) and keep the
subset whose windows admit an accurate truncated Legendre representation,
measured by the median $R^2$ of the $N$-term reconstruction over training
windows. Exchange (context $\Tobs{=}360$, horizon $\Tpred{=}30$, median
$R^2{=}0.98$) and M4-Hourly ($312/48$, $0.96$) pass; KDD ($312/48$,
$R^2{=}0.85$) sits at the boundary and is included to probe it; spiky
count-valued sets such as UberTLC ($R^2\approx0.33$ even after a log
transform) are excluded by design.

\textbf{Implementation.}
We use $N=50$ ($51$ coefficients) for all datasets, and context degree
$N_{\mathrm{obs}}=30$ ($60$ for KDD, where it lifts the median context-fit
$R^2$ from $0.81$ to $0.92$). The velocity MLP has $4{\times}256$ hidden
units ($6{\times}512$ for M4-Hourly and KDD), with a zero-initialized FiLM
generator when conditional, and trains for $50$K steps (batch $128$,
AdamW, lr $3\times10^{-4}$ cosine, clip $0.5$) with exact-EMD mini-batch
OT. We report mean $\pm$ std over $3$ seeds with the training-window pool
fixed.

\textbf{Tasks, metrics, baselines.}
\emph{Forecasting} uses CRPS, the mean quantile loss over the nine deciles
\cite{gneiting2007proper} from $K{=}100$ paths, as in TSDiff. For
\emph{irregular} contexts, a fraction $p\in\{0.3,0.5\}$ of context points
is removed uniformly at random before forecasting and the context
projection is fit on the survivors --- no imputation, no retraining.
\emph{Generation} uses the linear predictive score (LPS)
\cite{kollovieh2023tsdiff}: a ridge forecaster trained on $10{,}000$
synthetic windows, scored on real test data (lower is better; real data
is the oracle). Baselines are those reported by TSDiff
\cite{kollovieh2023tsdiff}, including DeepAR \cite{salinas2020deepar},
CSDI \cite{tashiro2021csdi}, and the TSDiff variants.

\section{Results}\label{sec:results}

\begin{table}[t]
\caption{Forecasting CRPS (mean $\pm$ std over 3 seeds; lower is better) on
two smooth TSDiff-benchmark datasets (Exchange, M4-Hourly) and one at the
scoping boundary (KDD). Baselines quoted from \cite{kollovieh2023tsdiff}.
Best per column in bold, second best underlined.}
\label{tab:forecast}
\centering
\footnotesize
\setlength{\tabcolsep}{6pt}
\begin{tabular}{lccc}
\toprule
Method & Exchange & M4-Hourly & KDD \\
\midrule
Seasonal Naive & $0.011 \pm 0.000$ & $0.048 \pm 0.000$ & $0.561 \pm 0.000$ \\
ARIMA          & $\underline{0.008 \pm 0.000}$ & $0.044 \pm 0.001$ & $0.547 \pm 0.003$ \\
DeepAR         & $0.011 \pm 0.003$ & $0.052 \pm 0.006$ & $0.414 \pm 0.027$ \\
Transformer    & $0.010 \pm 0.000$ & $0.040 \pm 0.014$ & $0.411 \pm 0.021$ \\
TFT            & $\mathbf{0.007 \pm 0.000}$ & $0.039 \pm 0.001$ & $0.581 \pm 0.053$ \\
CSDI           & $0.033 \pm 0.014$ & $0.040 \pm 0.003$ & $\underline{0.318 \pm 0.002}$ \\
TSDiff-Cond    & $0.013 \pm 0.002$ & $0.039 \pm 0.006$ & $0.754 \pm 0.007$ \\
TSDiff-Q       & $0.011 \pm 0.001$ & $\underline{0.036 \pm 0.001}$ & $\mathbf{0.311 \pm 0.026}$ \\
\midrule
LFM (ours)     & $0.009 \pm 0.000$ & $\mathbf{0.032 \pm 0.000}$ & $0.376 \pm 0.019$ \\
\bottomrule
\end{tabular}
\end{table}

\textbf{Forecasting.}
On the fully observed benchmark (Table~\ref{tab:forecast}) LFM is
competitive despite carrying no sequence model: the best CRPS on M4-Hourly
($0.032$ vs.\ TSDiff-Q's $0.036$) and, on Exchange, beating both TSDiff
variants ($0.009$ vs.\ $0.011/0.013$), behind only TFT and ARIMA on that
near-random-walk series. Sampling is cheap: $K{=}100$ paths take $32$
Euler steps of a ${\sim}0.3$M-parameter MLP in $\R^{51}$
(${\sim}50$\,ms/window), versus TSDiff's $100$ denoising steps over all
$L{=}360$ positions. KDD behaves as the scoping predicts: at the boundary
($R^2{=}0.85$) LFM ($0.376$) trails the diffusion baselines (TSDiff-Q
$0.311$) yet beats DeepAR, Transformer, and the classical methods.

\begin{table}[t]
\caption{Forecasting with irregularly observed context: CRPS when a
fraction $p$ of context points is removed uniformly at random before
forecasting (LFM is the thinning-augmented model; $p{=}0$ is the last row
of Table~\ref{tab:forecast}). TSDiff values ($p{=}0.5$, random missing)
quoted from \cite{kollovieh2023tsdiff}; M4-Hourly is not in their
missing-data study. Bold: best KDD result at $p{=}0.5$ across methods.}
\label{tab:irregular}
\centering
\footnotesize
\setlength{\tabcolsep}{6pt}
\begin{tabular}{llccc}
\toprule
 & Method & Exchange & M4-Hourly & KDD \\
\midrule
$p=0.5$ & TSDiff-Cond & $0.012 \pm 0.004$ & --- & $0.757 \pm 0.024$ \\
        & TSDiff-Q    & $0.013 \pm 0.000$ & --- & $0.397 \pm 0.042$ \\
\midrule
$p=0.3$ & LFM (ours)  & $0.009 \pm 0.001$ & $0.034 \pm 0.001$ & $0.382 \pm 0.018$ \\
$p=0.5$ & LFM (ours)  & $0.013 \pm 0.001$ & $0.039 \pm 0.003$ & $\mathbf{0.381 \pm 0.018}$ \\
\bottomrule
\end{tabular}
\end{table}

\textbf{Irregularly observed context.}
With the thinning augmentation, forecasts stay nearly flat as context
points are removed (Table~\ref{tab:irregular}): at $p{=}0.5$ Exchange moves
$0.009{\to}0.013$ and M4-Hourly $0.032{\to}0.039$, matching TSDiff's
mask-aware robustness ($0.012$ on Exchange) but with no imputation, no
mask-conditioned network, and no change to the model --- only the rows of
$\Psimat$ in the context projection change. On KDD the ranking flips:
TSDiff-Q loses $28\%$ under thinning ($0.311{\to}0.397$) while LFM moves
just $1\%$ ($0.376{\to}0.381$), making LFM the most accurate method at
$p{=}0.5$ on a dataset it trails when fully observed. The augmentation
leaves fully observed accuracy intact.

\textbf{Generation.}
The same coefficient space generates unconditionally, assessed by the LPS.
On Exchange LFM scores $0.011$ --- equal to the real-data oracle and the
best generator (TSDiff $0.012$), so the coefficient flow captures the
smooth Exchange distribution almost exactly. The heterogeneous
M4-Hourly mix ($0.181$) trails TSDiff ($0.045$): a rough \emph{marginal}
is harder to model unconditionally than its \emph{conditional} forecast,
which we leave to future work. The point is qualitative --- one
representation and recipe yield both tasks.

\section{Conclusion}

LFM models time series in the coefficient space of a truncated Legendre
expansion taken directly from raw signals: a fixed projection replaces the
autoencoder, the only learned part is a small MLP on $51$ interpretable
coefficients, and an irregularly observed context changes only the
projection --- a light training augmentation then makes the forecast
robust to $30$--$50\%$ missing points.
On the TSDiff benchmark LFM gives the best CRPS on M4-Hourly, beats both
TSDiff variants on Exchange, and matches real-data quality in Exchange
generation; on the boundary dataset KDD it trails the diffusion baselines
when fully observed --- as the smoothness scope predicts --- yet overtakes
them under $50\%$ missing context.
Next we plan a formal approximation-error analysis, evaluation on natively
irregular datasets, and extensions to imputation and anomaly detection.

\let\oldthebibliography\thebibliography
\renewcommand{\thebibliography}[1]{%
  \oldthebibliography{#1}%
  \setlength{\itemsep}{0pt}\setlength{\parskip}{0pt}}
\bibliographystyle{splncs04}
\bibliography{references}

\end{document}